\documentclass[letterpaper, 10 pt, conference]{ieeeconf}  %

\IEEEoverridecommandlockouts                              %
\usepackage{color}

\usepackage{color, colortbl}
\newcommand{\mycite}[2][]{%
      \def\tempa{#1}%
      \def\tempb{}%
      \ifx\tempa\tempb{\citeauthor{#2}~\shortcite{#2}}%
      \else{\citeauthor{#2}~\shortcite[#1]{#2}}\fi%
}

\usepackage{amsmath}
\usepackage{amsfonts}
\usepackage{amssymb}
\usepackage{paralist}
\usepackage{mathtools}
\usepackage{complexity}
\usepackage{algorithmic}
\usepackage[ruled,vlined]{algorithm2e}

\usepackage{amsmath} %
\usepackage{amssymb}  %

\usepackage{graphicx}
\usepackage{amssymb}
\usepackage{epstopdf}
\usepackage{amsmath}
\usepackage{amssymb}
\usepackage{multirow}
\usepackage{url}
\usepackage{hyperref}

\usepackage{xspace}

\newcommand{\rseg}{\textit{RoomsSeg}}

\newcommand{\roomba}{\textit{Roomba} }

\title{\LARGE \bf
	A Solution to Room-by-Room Coverage for Autonomous Cleaning Robots
}

\author{Alexander Kleiner$^{1}$, Rodrigo Baravalle$^{2}$, Andreas Kolling$^{1}$, Pablo Pilotti$^{1}$, Mario Munich$^{1}$%
    \thanks{$^{1}$ Authors are with iRobot Corp., 177 E. Colorado Blvd., Suite 400, Pasadena, CA 91105, USA.}        
    \thanks{$^{2}$ Author is with iRobot and CIFASIS-CONICET, Laboratory for System Dynamics and Signal Processing, Universidad         
                   Nacional de Rosario, Argentina.}
}

\usepackage{eso-pic}
\newcommand{\publicationnotice}{%
\AddToShipoutPictureFG*{\AtPageUpperLeft{\put(54,-10){%
\makebox(0,0)[lt]{\parbox[t]{504pt}{\fontsize{7}{8}\selectfont
2017 IEEE/RSJ International Conference on Intelligent Robots and Systems (IROS), pp. 5346--5352.\\
\href{https://doi.org/10.1109/IROS.2017.8206429}{https://doi.org/10.1109/IROS.2017.8206429}\\
\textcopyright~2017 IEEE. Personal use of this material is permitted. Permission from IEEE must be obtained for all other uses, in any current or future media, including reprinting/republishing this material for advertising or promotional purposes, creating new collective works, for resale or redistribution to servers or lists, or reuse of any copyrighted component of this work in other works.
}}}}}}

\begin{document}
\publicationnotice

\maketitle
\thispagestyle{empty}
\pagestyle{empty}

\SetKwFunction{rpp}{Extract-Obstacles}
\SetKwFunction{getN}{Neighbors}
\SetKwFunction{thresh}{Threshold}
\SetKwFunction{cc}{cc}
\SetKwFunction{ws}{ws}
\SetKwFunction{dt}{dt}
\SetKwFunction{pre}{Pre-Process}

\begin{abstract}
We introduce \rseg, a novel method for segmenting occupancy grid maps into regions
that represent rooms and corridors in the real world.
The segmentation is utilized for systematic room-by-room cleaning 
on autonomous vacuum cleaners running in private homes.
\rseg~is based on automated clutter removal and watershed segmentation on grid maps.
Segmented regions are merged into rooms by semantic decision rules.
Presented experimental results clearly indicate the efficiency and accuracy of the
approach when compared with state of the art methods. 
When deployed on cleaning robots,
a substantial decrease in mission time can be achieved.
\end{abstract}

\section{Introduction}
\label{sec:intro}
The problem of occupancy grid segmentation has been considered by researchers since decades.
While there exist a vast literature on algorithms for segmenting maps (see~\cite{boreman_16} for a recent survey), 
there exists no method that has been reliably executed on thousands of robots exposed to individual and cluttered
building floor plans as they are found in private homes. The method introduced in this paper aims for 
large-scale deployment on consumer robots with limited computational resources. 
While making use of existing techniques such as watershed segmentation, the goal of this work is to present
an end-to-end system that deals with heavy noise (clutter) on grid maps as well as limitations of watershed segmentation
by applying reasoning techniques on the extracted regions.
At the time of writing this paper, the method has been internally tested on several thousand individual grid maps.

In this paper we introduce \rseg, a novel method to segment occupancy grid maps into regions
that represent rooms and corridors in the real world.
Map segmentation facilitates room-by-room cleaning on automated vacuum cleaners in private homes.
Systematic cleaning on segmented maps has the advantage of optimized performance and robot behavior predictability.
\rseg{} improves performance on commercially available robots that 
explore the environment while cleaning.
First, execution aims to reach optimality by avoiding
unnecessary changes in direction when traversing
an open environment.
Second, by knowing predefined boundaries, frequent traveling across
rooms while cleaning can be eliminated.
This makes the behavior more understandable to the user, who would expect the robot to systematically finish one room after another.

\begin{figure}
    \begin{tabular}{cc}
        \includegraphics[angle=90,width=0.45\columnwidth]{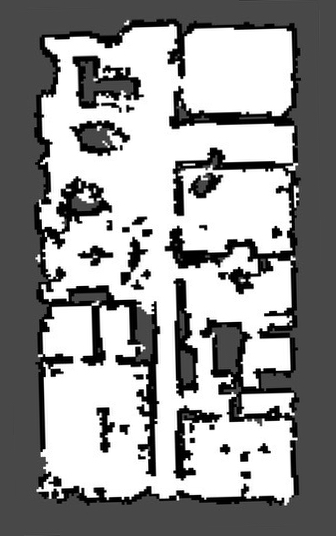} &
        \includegraphics[angle=90,width=0.45\columnwidth]{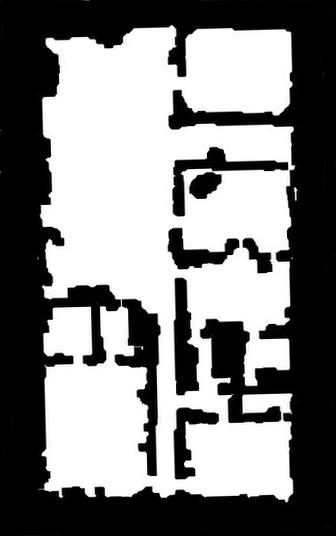} \\
				(a)  & (b) \\
        \includegraphics[angle=90,width=0.45\columnwidth]{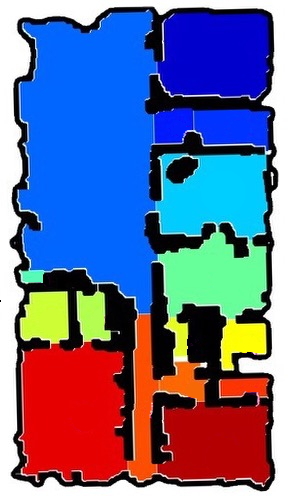} &
        \includegraphics[angle=90,width=0.45\columnwidth]{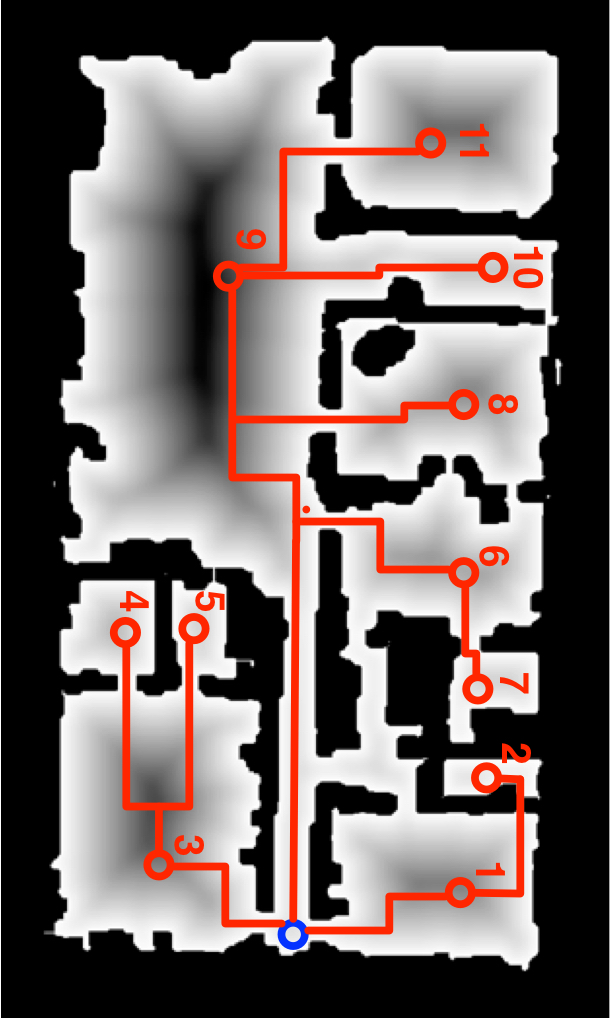} \\
		(c)  & (d) \\
    \end{tabular}
 \caption{Motivating example: showing (a) input occupancy grid from a three bedroom apartment, (b) pre-processed and clutter-cleaned map, (c) region segmented map, and (d) computed waypoints and sequence for room-by-room cleaning.}
\label{F:mot}
\end{figure}

In \rseg{} grid maps are first cleaned from clutter and then segmented by applying watershed segmentation.
The resulting regions are then merged into corridors and rooms according to heuristic decision rules.
Then for each region, starting locations and directions are calculated for systematic room cleaning (see Figure~\ref{F:mot}).
Finally, regions are systematically cleaned by the robot according to the shortest sequence computed by 
route optimization. The system has been fully integrated into a test environment on the \roomba $980$. Results from the segmentation are visualized
to the user on a phone or tablet application in real-time. 
Experimental results presented in this paper demonstrate the efficiency and accuracy of \rseg{} when compared to state of the art approaches resulting in an increase in cleaning efficiency 
on the \roomba $980$.
The automated segmentation of grid maps has been considered by several researchers in the past.
Previous efforts considered the computationally expensive extraction of lines using the hough transform~\cite{capobianco2014automatic,liu20122d},
the deployment of weak classifiers with AdaBoost~\cite{MartinezMozos05},
and the deployment of Associative Markov Networks~\cite{MartinezMozos07a}.
Several other segmentation techniques are based on building Voronoi graphs that consist 
of vertices with maximal distance to at least two obstacles in the map~\cite{choset1997incremental,lau2010improved}.
In contrast to these methods, our method utilizes entire sets of vertices with similar distance in order to compute the segmentation.
A very good overview on the problem of room segmentation is provided by Boreman et al.~\cite{boreman_16}. We base our evaluation on algorithms presented in this survey.

The reminder of this paper is organized as follows. 
Section~\ref{sec:regseg} introduces the process of regions segmentation, Section~\ref{sec:clutter} the
removal of clutter from regions, and Section~\ref{sec:rg} the construction of region graphs.
In Section~\ref{sec:exec} we describe the integrated systems on the \roomba and experimental results
in Section~\ref{sec:results}. We finally conclude in Section~\ref{sec:conclusion}.

\section{Region Segmentation}
\label{sec:regseg}

In contrast to related work~\cite{MartinezMozos05}, our method performs room segmentation directly on occupancy grid maps rather than
on range measurements. This has the disadvantage that the segmentation can only take place after a sufficiently large part of the environment has been explored. On the other hand, it has the advantage that the segmentation can be carried out at much lower computational cost. 
In this section we describe the process of segmenting an occupancy grid map $p\left( m | z_{1:t}, x_{1:t} \right)$, where $z_{1:t}$ are sensor observations and $x_{1:t}$ the trajectory of the robot, into a set of regions.
It is assumed that the map is represented as a gray scale image in the form $I(u,v)$ holding for each image pixel $<u,v>$ a grey scale value that represents the probability of occupation at the corresponding location in the real world. Typically, $0.0$ corresponds to free, $1.0$ to occupied, and $0.5$ to unexplored areas.

\subsection{Pre-processing}
As an initial pre-processing step a median filter for noise reduction on the input image $I$ is applied.
The median filter replaces each pixel with the median of neighboring pixels within a window of $3 \times 3$ or $5 \times 5$ pixels to reduce noise while preserving edges in the image.

The image is automatically rotated in order to align major walls of the occupancy grid with the global coordinate frame. To this end, we compute the binary image $M$ from $I$ by thresholding:
\begin{equation}
 	M \left(u,v \right) \leftarrow 
	\begin{cases}
		1		& \text{for} \, I\left(x,y \right) \geq 0.5 \\
		0 		& \text{else}
	\end{cases}
	\label{eq:thresholding}
\end{equation}
 
The set of major lines occurring in the image is extracted by applying the
hough transform~\cite{illingworth1988survey} on $M$.
From the set of line angles $\phi \in \Phi$ normalized to the interval $\{ \phi \mid {-\frac{\pi}{2} \leq \phi \leq \frac{\pi}{2}} \}$
we compute a histogram with a bin size of $0.5^\circ$. 
The angle for auto rotation is then determined by the fullest bin of line angles.
The rotated binary image is further processed by \textit{morphological closing} in order to improve the later segmentation process.
A morphological close operation on the image is a dilation $(M \oplus S)$ followed by an erosion $(M \ominus S)$:
\begin{equation}
	\left( M \bullet S \right)  = (M \oplus S) \ominus S
\end{equation}
Dilation $M \oplus S$ is computed by applying a structuring element $S \in \mathbb{Z}$ that defines a particular pixel neighborhood. We choose a $3 \times 3$ square matrix and apply it to $M$ by
$\left( M \oplus S \right) =  \bigcup_{p \in M} S_p$.
Erosion can be computed in a straightforward manner by applying dilation to the inverse and then inverting again
$\left( I \ominus S \right) = \overline{( \overline{I} \oplus S )}$.

\subsection{Watershed Segmentation}
\label{S:seg}			
A watershed segmentation of an image $X$ with width $n$ and height $m$ is computed based on the distance transform ~\cite{butt1998optimum}. Algorithm~\ref{alg:distT} depicts the used two pass algorithm to compute the distance transform that runs in $O\left( N \right)$, where $N$ is the number of pixels. In our implementation the distance transform $\dt(X)$ computes at each pixel the distance to the nearest pixel in the original image $X$ with value $1$. Applying it to the inverse, i.e., $\dt(\overline{X})$, does the opposite and computes distance to the nearest pixel in the original image $X$ with value $0$. 
\SetKwProg{alg}{Algorithm}{}{}
\newcommand{\sobst}{S}
\newcommand{\dobst}{\Delta}
\SetKwFunction{dt}{dt}
\begin{algorithm}
\small
\alg{\dt($X$)}{

     \For{$x\gets1\ldots n$}{
         \For{$y\gets1\ldots m$}{
                 $ DT \left(x,y \right) \leftarrow \begin{cases}
                     0        & \text{if} \, X\left(x,y \right)=1 \\
                     n+m             & \text{otherwise}
                 \end{cases}$
         }
     }
	\tcp{Forward}
	\For{$x\gets2\ldots n-1$} {
		\For{$y\gets2\ldots m-1$} {
		$ DT \left(x,y \right) \leftarrow$ 
		$ \min\limits_{x',y' \in \{0,-1,1\}}$  
		$ \left( DT\left( x-x',y-y' \right)  + \| (x',y')' \|  \right),$ 
		}
	}
	\tcp{Backward}
	\For{$x\gets{(n-2)}\ldots 1$} {
		\For{$y\gets{(n-2)}\ldots 1$} {
			$ DT \left(x,y \right) \leftarrow$ 
			$ \min\limits_{x',y' \in \{0,-1,1\}}$ 
			$ \left( DT \left( x-x',y-y' \right)  + \| (x',y')' \|  \right)$ 
		}
	}
}
\caption{\label{alg:distT} Two-pass distance transform}
\normalsize
\end{algorithm}
The watershed transform~\cite{digabel1978iterative} partitions an image into a set of regions based on the distance transform at each location.
The intuitive idea underlying this approach comes from geography. One can imagine the 
distance transform as a topographic relief, e.g., by taking distance values as elevations, which is 
then flooded with water rising from below.
We are utilizing a method that simulates the flooding in a iterative manner~\cite{Soille_et_al90}.
The basic idea is to start from areas with lowest elevation, i.e., largest distance to obstacles, while progressively filling up
these basins with water. At some point the water from two different basins will meet, which triggers the building 
of a watershed. The algorithm terminates when everything is flooded and we then obtain a region for each basin with watersheds acting as transitions between these regions. 
The algorithm runs in $O\left( N \log N  \right)$.

In the following we denote by $\ws(X)$ the watershed segmentation of a binary image $X$.
The watershed image contains at each pixel the label for the respective region. 
We write $\mathcal{R} = \{r_1, r_2, \dots, r_n \}$  for the regions which are extracted by the connected components function $\mathcal{R} = \cc_R \left( \ws(X) \right)$. Each $r_i$ is a set of pixels for the region. Similarly, let $\mathcal{T} = \cc_T \left( \ws(X) \right)$ with $\mathcal{T} = \{t_1, t_2, \dots, t_m \}$ describe the transitions between regions with each $t_i$ containing the pixels that are on the watershed between two regions. 

\subsection{Region Features}

In order to facilitate further processing we introduce a set of features that are computed for every region $r_i \in \mathcal{R}$. These features are used in Section~\ref{sec:clutter} to remove clutter and in Section~\ref{sec:rg} to determine whether to merge adjacent regions. The following features are considered:
\begin {itemize}
	\item Bounding box $B(r_i)$ 
	\item Convex hull $C(r_i)$ 
	\item Pixel area $A(r_i)$ 
	\item Solidity $S(r_i) = \frac{C(r_i)}{A(r_i)}$
	\item Major axis length $L^{\lambda_1}(r_i) = \lambda_1$
	\item Minor axis length $L^{\lambda_2}(r_i) = \lambda_1$
	\item Major axis direction $D^{\lambda_1}(r_i) = {\vec{e}_1}$	
	\item Minor axis direction $D^{\lambda_2}(r_i) = {\vec{e}_1}$	
	\item Eccentricity $E(r_i) = \sqrt{1 - \frac{\lambda_2}{\lambda_1}}$
	\item Orientation $\Phi(r_i)$
\end {itemize}
Where $\lambda_1,\lambda_2$, with $\lambda_1 > \lambda_2$, 
denote the ordered Eigenvalues of the principle components of set $r_i$, 
and ${\vec{e}_1}$ the major axis direction of region $r_i$.
The symmetric positive definite covariance matrix for a set of $n$ pixels $\{{p_1},{p_2},\dots,{p_n}\}$ with ${p_j}=(x_j,y_j)^T$ and ${p_j} \in r_i$ is given by:
\begin{equation}
\Sigma = \frac{1}{n}\sum_{i=1}^{n}{ ({p_i}-{\mu})^T({p_i}-{\mu}) },
\end{equation}
where ${\mu}$ denotes the centroid of the point cloud given by ${\mu} = 1/n\sum_{i=1}^n{{p_i}}$.
From the covariance matrix $\Sigma$ we obtain the Eigenvalues by:
\begin{equation}
	\lambda_{1,2} = \Sigma_{11}+\Sigma_{22} \pm \sqrt{(\Sigma_{11}-\Sigma_{22})^2 + 4 \Sigma_{12}^2} \\
\end{equation}
and orientation by:
\begin{equation}
	\Phi = \frac{1}{2} \tan^{-1} \left( \frac{2\Sigma_{12}}{\Sigma_{11}-\Sigma_{22}} \right)
\end{equation}

\section{Clutter Removal}
\label{sec:clutter}

In this section we describe further processing steps that identify clutter in the image $M$. Clutter refers to obstacles in $M$ that are not part of the static and room-like structures of a home and should hence not influence the region segmentation. Dynamic obstacles, furniture, pets, noise or errors in the mapping process may all lead to additional clutter in the map that obfuscate its real structure. 

\begin{figure}
    \begin{tabular}{ccc}
		\centering
        \includegraphics[angle=0,width=0.29\columnwidth]{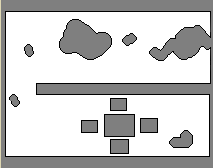} &
        \includegraphics[angle=0,width=0.29\columnwidth]{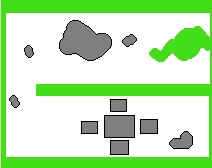} &
        \includegraphics[angle=0,width=0.29\columnwidth]{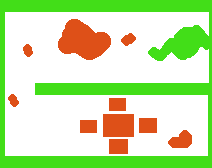} \\
		(a) & (b) & (c) \\
        \includegraphics[angle=0,width=0.29\columnwidth]{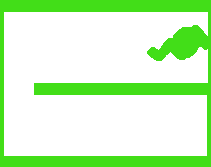} &
        \includegraphics[angle=0,width=0.29\columnwidth]{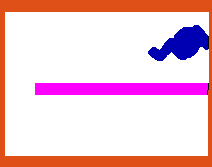} &
        \includegraphics[angle=0,width=0.29\columnwidth]{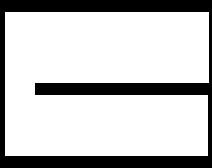} \\
		(d) & (e) & (f) 
    \end{tabular}
 \caption{Process of clutter filtering: 
			(a) input image $M$, 
			(b) extraction of boundary $B$ (green), 
		 	(c) extraction of boundary detached obstacle pixels $\mathcal{R}_{det}$ (red) and  
		 	(d) boundary attached obstacle pixels $\mathcal{R}_{att}$ (green), 
		 	(e) discrimination of walls from (red, cyan) from clutter by clutter analysis,
			(f) removal of clutter.}
\label{fig:extObst}
\end{figure}

First, we identify the boundary of an image $X$ by computing the connected set of all obstacle pixels starting at pixel $(1,1)$. Note that for our map $M$ we assume that all pixels on the edges of the image have value $1$ after thresholding, 
i.e., the map is bounded by either obstacles or unexplored regions (see Equation~\ref{eq:thresholding}). 
Then we determine all detached obstacles $\mathcal{R}_{det}$, i.e., all obstacles that are not connected to the boundary.
The attached obstacles $\mathcal{R}_{att}$ are computed by segmenting the boundary using $ws(.)$ and removing all regions that contain pixels on the edges of the original image. Let us denote the set of these obstacle regions on the edges as $\mathcal{R}_{bou}$. 
This provides us with a set of obstacle regions, $\mathcal{R}_{obs} = \mathcal{R}_{att} \cup \mathcal{R}_{det}$, as the basis for our clutter classification. Algorithm~\ref{alg:extObst} and Figure~\ref{fig:extObst} describe the computation of the obstacle regions from a binary image in detail.
\SetKwFunction{obstExt}{obstExt}
\begin{algorithm}
\small
\alg{obstExt($X$)}
{

		$DT \leftarrow \dt(\overline{X})$ %
		
		$C \leftarrow \emptyset, Q \leftarrow \emptyset$ \tcp{Closed list and queue}	
		
		$Q.PUSH( (1,1) )$ \tcp{Initial pixel}   
        
		\tcp{Initialize Boundary}
		\For{$u\gets1\ldots n$} { 
			\For{$v\gets1\ldots m$}{		
				$B(u,v) \leftarrow 0$ 
				}
		}
		
		\While{$Q\neq\emptyset$} 
		{	
			$p \leftarrow Q.POP()$ 	
			
			$C \leftarrow C \cup \{ p \}$ 
			
			$B(p) \leftarrow 1$
			
			\If{$DT (p) \geq 1 $} {				
				
				\For{$q \in \getN(p)$} {
					\If {$q \notin C$} {
						$Q.PUSH(q)$
					}
				}
	        }
		}

		$\mathcal{R}_{det} \leftarrow \cc_R( X - B)$

		$\mathcal{R}_{att} \leftarrow \cc_R( \ws(B) )$
        
	    $\mathcal{R}_{bou} \leftarrow \{ r ~| ~r \in \mathcal{R}_{att}, (x,y) \in r, x=1 \text{ or } y=1 \}$
        
		$\mathcal{R}_{att} \leftarrow \mathcal{R}_{att} \setminus R_{bou}$
        
        $\mathcal{R}_{obs} \leftarrow \mathcal{R}_{att} \cup \mathcal{R}_{det}$

}
\caption{\label{alg:extObst} Obstacle Region Extraction.}
\normalsize
\end{algorithm}

The following filter rules distinguish between walls and clutter in $\mathcal{R}_{obs}$ by construction a set $\mathcal{R}_{3}$ of obstacle regions that are not clutter. Consequently, $\mathcal{R}_{obs}\setminus \mathcal{R}_{3}$ is then only clutter.

\SetKwFunction{mline}{maxline}
\begin{equation}
\begin{aligned}
	&	\mathcal{R}_{1} = {} \mathcal{R}_{obs} \setminus \left\{  r_i  \in \mathcal{R}_{obs}\,\middle|\, A(r_i) < \eta_1  \wedge  E(r_i) < \eta_2  \right\},   \\
	&	\mathcal{R}_{2} = {} \mathcal{R}_{1} \setminus \left \{  r_i  \in \mathcal{R}_{1}\,\middle|\, \mline(r_i) < \eta_3  \right \}, \\
	&	\mathcal{R}_{3} = {} \mathcal{R}_{2} \setminus \left \{E(r_i) < \eta_4  \wedge S(r_i) < \eta_5 \right \}.
\end{aligned}
\label{E:room_merge}
\end{equation}
The function $ l=\mline(r_i) $ returns the length of the longest line segment found on the boundary of region $r_i$. We utilize
an efficient Split-and-Merge algorithm for detecting lines in region boundaries~\cite{nguyen2005comparison}.
In our implementation we used $\eta_1 = 0.0$, $\eta_2 = 2.0$, $\eta_3 = 0.7$, $\eta_4 = 0.8$, $\eta_5 = 0.38$.

\section {Region Graph computation}
\label{sec:rg}
In this section we describe the process of constructing a region graph ${G_R}=(V,E)$ 
from a map represented by an image $M$, preprocessed as described in Section \ref{sec:regseg}. 

Let $M' = Im(\mathcal{R}_3 \cup \mathcal{R}_{bou})$ be the binary image constructed from obstacle regions computed with $\obstExt(M)$ by setting all pixels from $\mathcal{R}_3 \cup \mathcal{R}_{bou}$ in $M'$ to $1$ (occupied). 
Then let $\mathcal{R} = \cc_R(\ws ( M' ) )$ and $\mathcal{T} = \cc_T(\ws ( M' ) )$ as described in Section~\ref{sec:regseg}.

We now construct a region graph ${G_R}$ for which each vertex $v_i \in V$ represents a region from $\mathcal{R}$, written $v_i = \left< B_i, C_i, A_i, S_i, L^{\lambda_1}_i, E_i, \phi_i \right>$,
and each edge $e_{ij} \in E$ represent a transition between two regions, 
written $e_{ij} = \left<v_i, v_j, t_{ij} \right>$. Here $t_{ij} \in \mathcal{T}$ is the 
set of transition pixels between $v_i$ and $v_j$. 
To reduce the size of the region graph we merge vertices that satisfy a set of rules. 
These rules were derived from several experiments with watershed
segmentation on occupancy grids obtained from real environments. 
We distinguish between rules that merge vertices that belong to the same room and those that merge vertices along corridors. These rules implicitly define the notion of room and corridor. 

\subsection{Room merging}
Equations~\ref{E:room_merge} summarizes the rules for merging vertices to obtain rooms by constructing a set of edges, $E_4$, that are to be kept. The corresponding set $E_m = E \setminus E_{4}$ contains all edges whose vertices are to be merged in ${G_R}$.
Merging two neighboring vertices also merges their respective regions and updates its features. 

Here $\min_{i|j}(X)$ 
and $\max_{i|j}(X)$ denote abbreviations for $\min(X(r_i), X(r_j))$ and $\max(X(r_i), X(r_j))$, respectively.
Function $N\left( r_i \right)$ returns the neighbors of $r_i$,  
function $reg\left(t_{ij}\right)$ returns a line segment computed by linear regression from transition pixels $t_{ij}$,
and function $merge(r_i, r_j)$ returns a new region resulting from merging regions $r_i$ and $r_j$.

\small
\begin{equation}
\begin{aligned}
        & E_{1} = E \setminus \left\{  e_{ij} \,\middle|\, \min_{i|j} \left( A \right) < \theta_1 \wedge
                \min_{i|j} ( \left| N \right|) \leq 1  \right\}, \\
        & E_{2} = E_{1} \setminus \left\{  e_{ij} \,\middle|\,  \lVert reg\left(t_{ij}\right) \rVert < \theta_2 \right\}, \\
	    & E_{3} = E_{2} \setminus \left\{  e_{ij} \,\middle|\, \frac{\max_{i|j}(A)}{\min_{i|j}(A)} < \theta_{3} \wedge \frac{\min_{i|j}(L^{\lambda_1}_i)}{ \lVert reg\left(t_{ij}\right) \rVert }  < \theta_{4} 
\right\}, \\
    	& E_{4} = E_{3} \setminus \left\{  e_{ij}  \,\middle|\, \frac{S(merge(r_i,r_j))}{S(r_i)+S(r_j)} \right\} < \theta_4.
\end{aligned}
\label{E:room_merge}
\end{equation}
\normalsize

The rule constructing $E_1$ removes edges between small regions and larger regions. Rule $E_2$ removes edges with large transitions. Rule $E_3$ removes edges between regions of similar size and similar major axis length versus door length. Rule $E_4$ removes edges when the total solidity after a merge does not significantly increase the sum of each region's solidity. 

\subsection{Corridor merging}
\begin{figure}
    \begin{tabular}{c}
        \includegraphics[width=0.95\columnwidth]{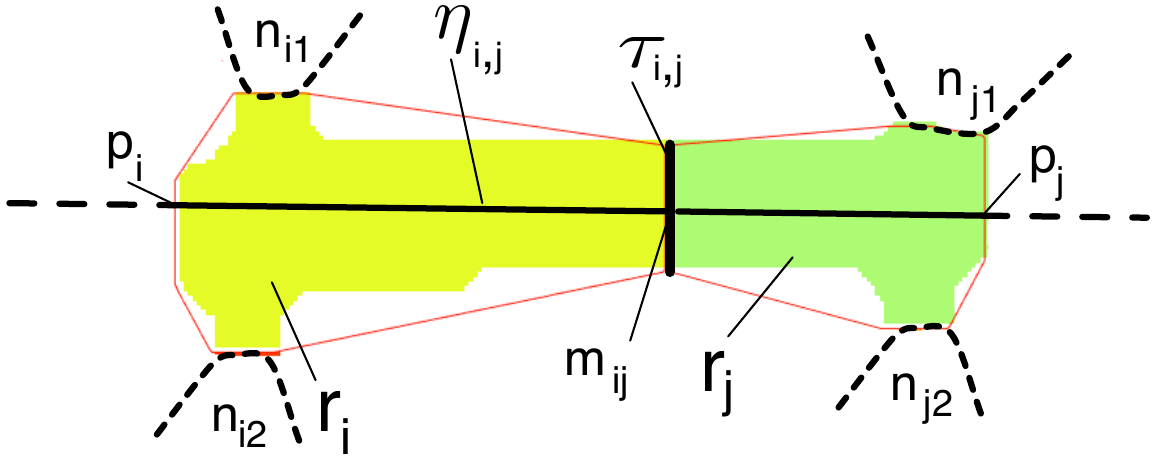}
    \end{tabular}
 \caption{Example for merging two regions into a corridor.}
\label{fig:corr_merge}
\end{figure}

The second set of merging rules is intended to construct vertices that corresponds to corridors and larger rectangular rooms. 
Corridors are typically oblong structures which can be connected with several rooms but maximally two other corridors.
Therefore, a vertex $v_i$ and its associated region $r_i$ belong to a corridor when it does not connect to more than two other corridors,
whereas connections to rooms 
can be ignored (see Figure~\ref{fig:corr_merge}).
It is assumed that corridors are significantly wider than the transition areas leading from the corridor into rooms.
Thus, vertices are only considered as being part of a corridor when
$
	N_{corr}(r_i) = \{ r_j \mid  r_j \in N(r_i) \wedge \frac{t_{ij}}{L^{\lambda2}_i} > \delta \}
$
and $N_{corr}(r_i) \leqslant 2$, where $\delta$ is a threshold parameter.
Regions with the correct number of neighbors do not necessarily qualify as a corridor.
Regions forming a corridor are typically of similar width relative to the main direction of the corridor.
This observation servers as a basis for merging vertices into corridors.
Let $\tau_{ij} = reg\left(t_{ij}\right)$ be a line segment computed by linear regression of transition pixels $t_{ij}$,
and ${m}_{ij} = mid(\tau_{ij})$ the midpoint of this segment.
Let $\eta_{ij}$ be the line segment perpendicular to $\tau_{ij}$ with ${m}_{ij} \in \eta_{ij}$. 
Then, ${p}_i \in \eta_{ij} \cap C(r_i)$ and ${p}_j \in \eta_{ij} \cap C(r_j)$ denote the points at 
the outer intersections between $\eta_{ij}$ and the convex hulls of regions $r_i$ and $r_j$, respectively (see Figure~\ref{fig:corr_merge}).
Our goal is to evaluate the shape similarity, e.g., average width within the main direction of the corridor.
To this end we sample the point set 
\begin{equation}
        S_n = \left \{  {p}_i + \frac{k}{n} \left( {p}_j 
        - {p}_i \right)  \,\middle|\,  \forall k \in \{1,2, \dots ,n \} \right\}
\end{equation}
from line segment $\overline{{p}_i, {p}_j}$
at $n$ locations and compute at each point ${p}_k$ the width $w_c(S_n(k))$ of the convex hull.
Now we are able to compute the variance of the width by
$ s^2 = \frac{1}{n-1} \sum^n_{k=1}{\left( w_c(S_n(k)) - \mu \right)^2}$,
with $\mu = \frac{1}{n}\sum_{i-1}^n w_c(S_n(k))$.
Note that $n$ can be chosen with respect to the length of both regions, e.g., $n =\lfloor \alpha \, \rVert  \overline{{p}_i, {p}_j} \rVert \rfloor$.
Finally, all vertices are merged into a corridor for which $s^2 < \xi$ holds, where $\xi$ is a threshold parameter.

\section{Room-by-room Cleaning}
\label{sec:exec}
The automated region graph generation described in Section~\ref{sec:rg} is used as a basis for planning and executing the 
cleaning behavior of the robot.
The region graph is utilized for subsequently cleaning all rooms and corridors until the 
entire environment has been covered.
Within each region, complete coverage is achieved by executing 
a method for systematic floor coverage described in 
~\cite{goel2013systematic}.
To this end, for each region $r_i \in \mathcal{R}$ a simplified polygon is calculated.
This is carried out by computing the set of boundary points for each region.
Then, we apply the Ramer-Douglas-Peuker algorithm~\cite{douglas1973algorithms} on these sets 
in order to yield simplified polygons representing each region.
The simplified polygons are then converted into rectangles that serve as input for the coverage 
procedure.

Our adjusted version of the algorithm described in~\cite{goel2013systematic}
requires as input a bounding rectangle and 
an initial location and direction for starting the ranking. 
Ranking is the process of systematically covering rectangles by a snake-like trajectory while
avoiding obstacles.
It is important that initial starting locations are free from obstacles, 
as well as reachable by the robot's path planner from any location on the map.
This is accomplished by selecting starting locations with respect to 
the distance transform computed on the original map.
The distance transform represents at each location the distance to the nearest obstacle.
We select as starting points obstacle free locations that are close to the far out corner 
points of the rectangles. This is carried out by a local search initialized at corner locations
that traverses the distance map until a starting location free from obstacles is found.  

The overall completion time of room-by-room cleaning is minimized by computing the sequence 
of regions that yields the shortest travel time between them.
This problem is known as the traveling salesman problem (TSP), and finding the optimal solution is generally %
$\NP$-hard.
 Thus we utilize the \textit{2-opt} solver~\cite{croes1958method} that efficiently computes near-optimal solutions for the TSP.
The algorithm improves sequentially in terms of a local search an arbitrary initial 
route by reordering the sequence.
\begin{figure}
    \begin{tabular}{c}
            \includegraphics[angle=0,width=0.99\columnwidth]{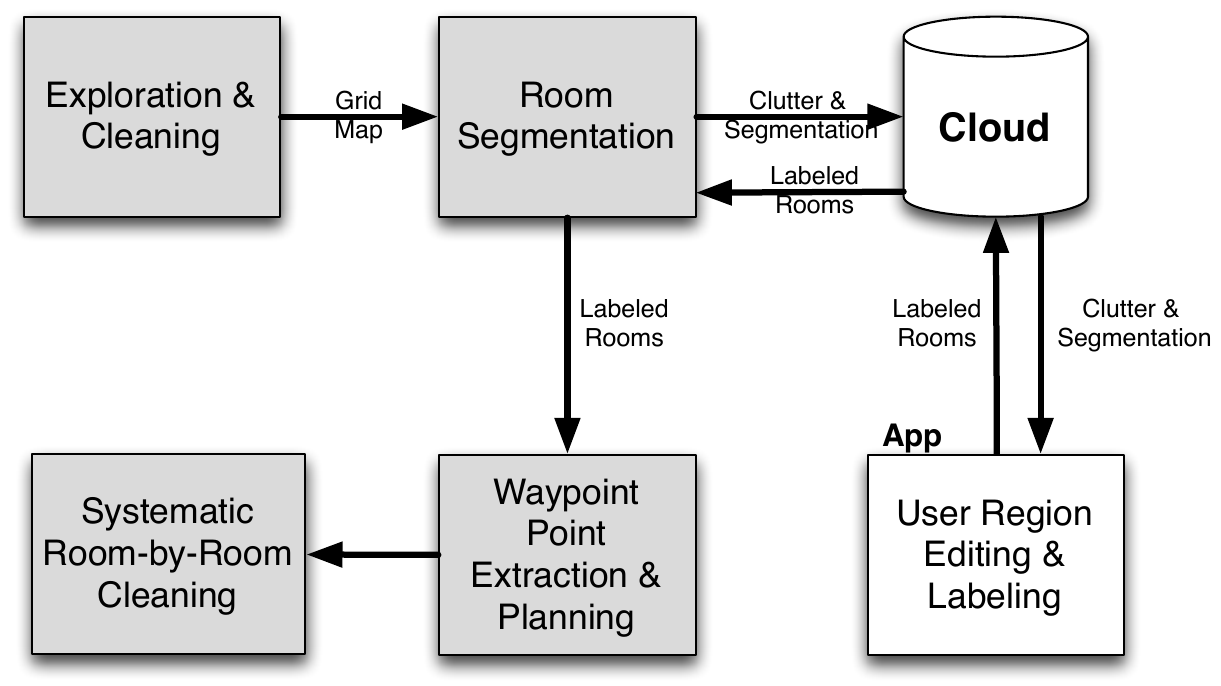} \\
    \end{tabular}
 \caption{Room-by-Room Cleaning Work Flow. Auto-detected clutter regions and auto-generated region segmentation
          from grid maps are sent to the Cloud. They can be labeled and modified by the user via a 
          cloud service and phone/tablet App. The labeled rooms are then utilized by the robot for systematic cleaning. .}
\label{F:workflow}
\end{figure}

Figure~\ref{F:workflow} depicts the overall work flow of the proposed system. 
Automatically detected clutter and generated region segmentation are sent from
the robot to the Cloud. The user can then label and edit clutter areas and segmented regions
via an App running on a phone or tablet.
The labeled rooms are then sent back to the robot and used there for the systematic
or user pre-selected cleaning of rooms.
Here the long term goal is to utilize user feedback collected in the Cloud
to incrementally improve clutter detection and region graph generation.

\section{Results}
\label{sec:results}
\begin{figure}
    \begin{tabular}{cc}
        \includegraphics[angle=0,width=0.45\columnwidth]{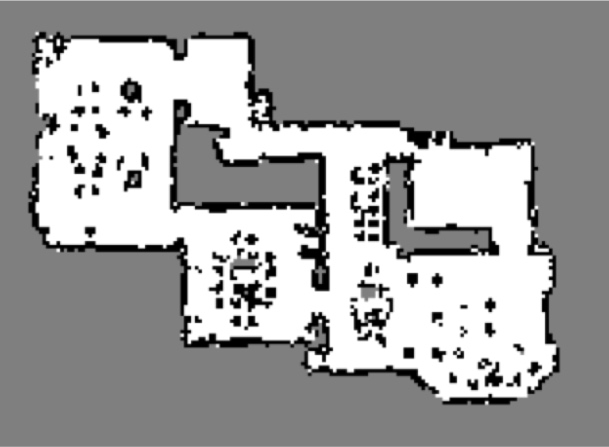} &
        \includegraphics[angle=0,width=0.45\columnwidth]{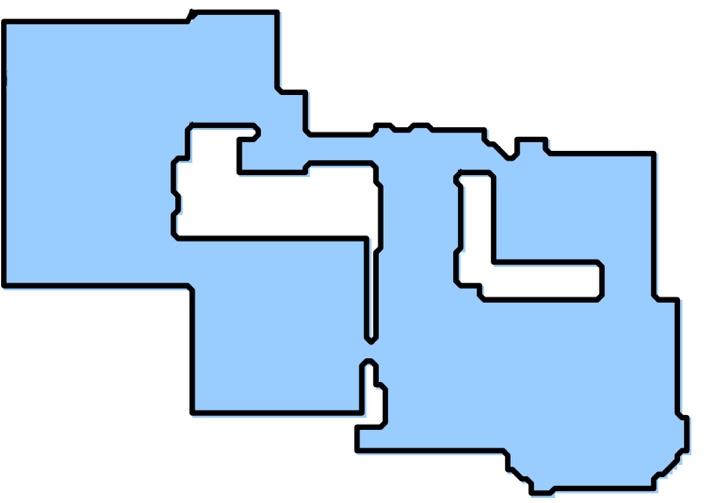} \\
		(a) & (b) \\
        \includegraphics[angle=0,width=0.45\columnwidth]{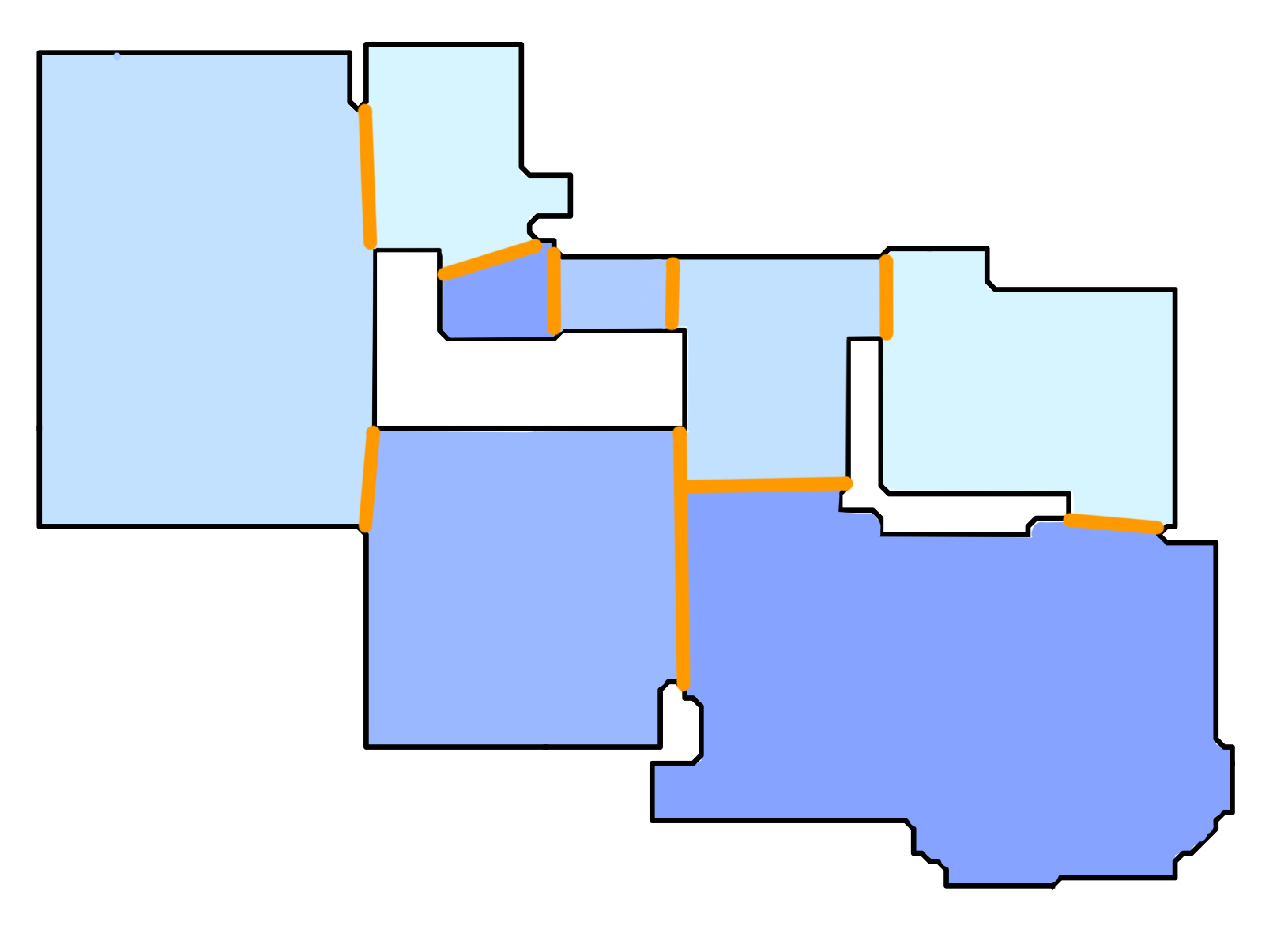} &
        \includegraphics[angle=0,width=0.45\columnwidth]{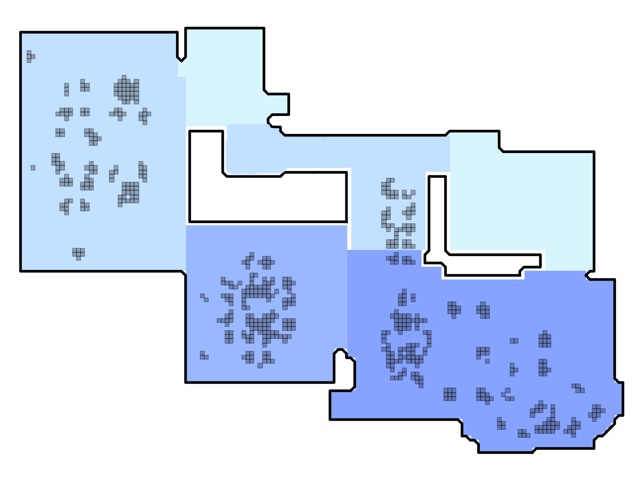} \\
		(c) & (d) \\
    \end{tabular}
 \caption{Results from maps generated on the \roomba 980: (a) occupancy map generated on the robot. (b) 
 binary image after pre-processing and clutter removal. (c) watershed segmentation, and (d) region merging with superimposed clutter.}        
\label{F:app2}
\end{figure}

In this section results from evaluating \rseg{} and room-by-room cleaning are presented.
Figure~\ref{F:app2} depicts the processing pipeline of~\rseg{}.
After pre-processing and clutter removal of the input image, the map is segmented into room regions and then merged into rooms and corridors.
\subsection{Performance Evaluation}
In this section we evaluate the performance of \rseg{} on occupancy grid maps generated from data by either laser range finders or bumper sensor found on the \roomba cleaning robots.
We base our evaluation on state of the art methods that were presented within a recently published literature survey and evaluation on room segmentation~\cite{boreman_16}.
In this study four implementations of popular methods were presented, which are \emph{morphological segmentation}, \emph{distance transform-based segmentation}, \emph{voronoi graph-based segmentation}, and
\emph{feature-based segmentation}. The reader is advised to consult~\cite{boreman_16} for a thorough description of these methods.
\begin{figure*}
	\centering
    \begin{tabular}{ccccc}
        \includegraphics[angle=0,width=0.35\columnwidth]{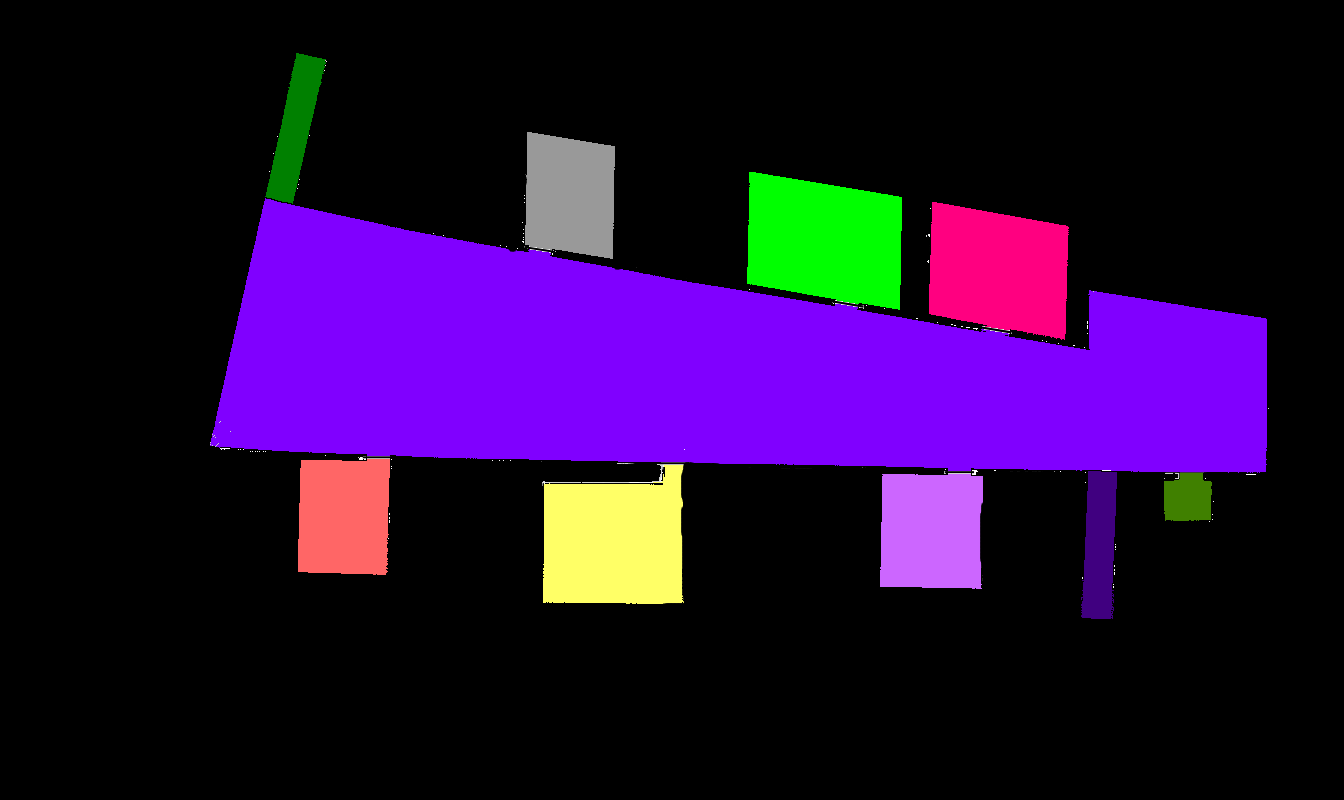} &
        \includegraphics[angle=0,width=0.35\columnwidth]{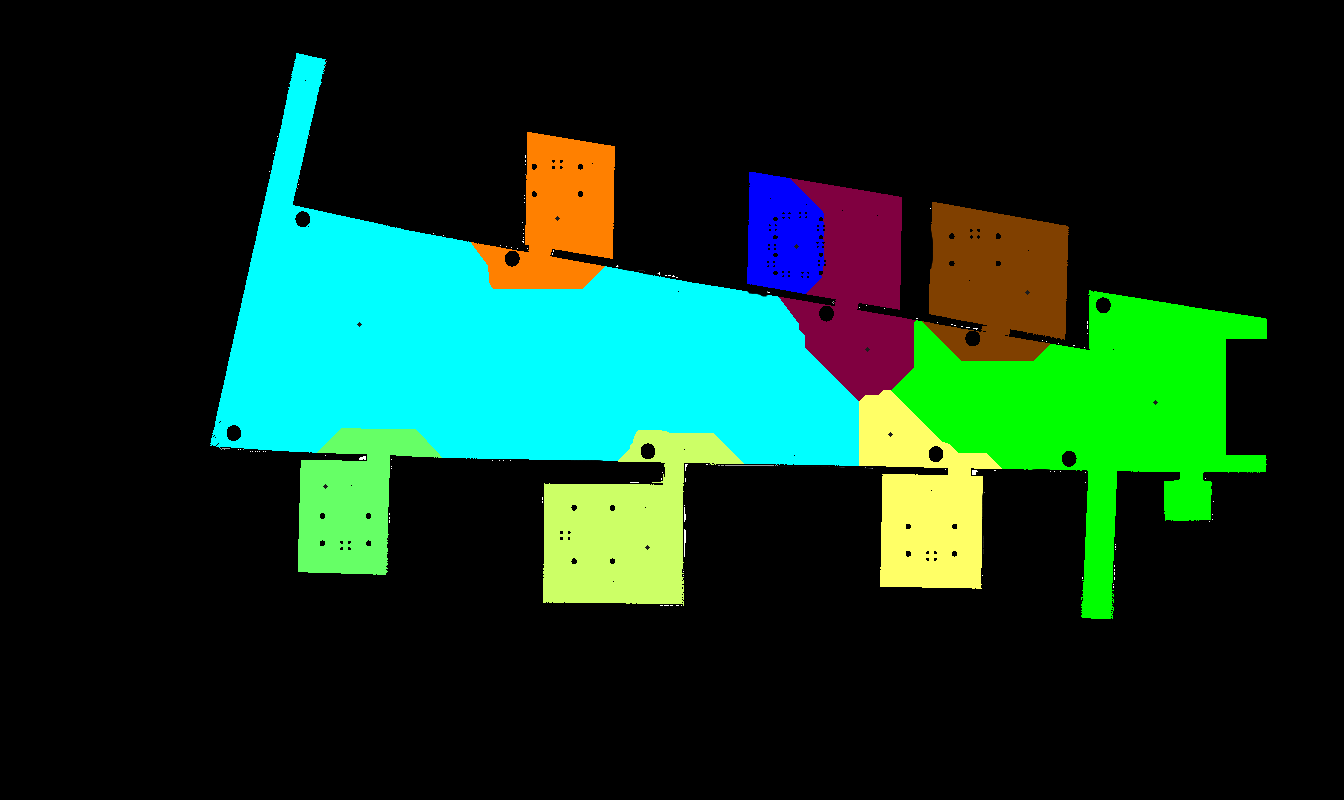} &
        \includegraphics[angle=0,width=0.35\columnwidth]{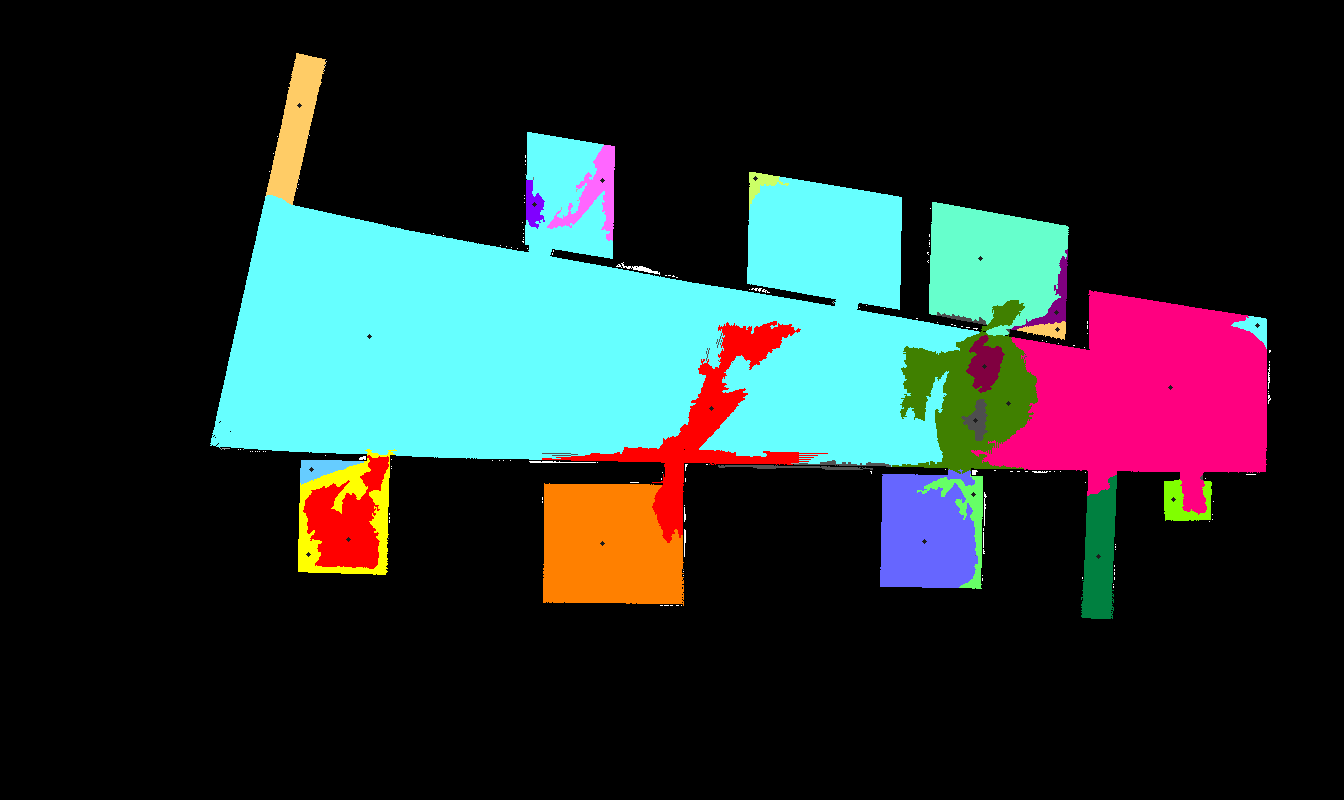} &
        \includegraphics[angle=0,width=0.35\columnwidth]{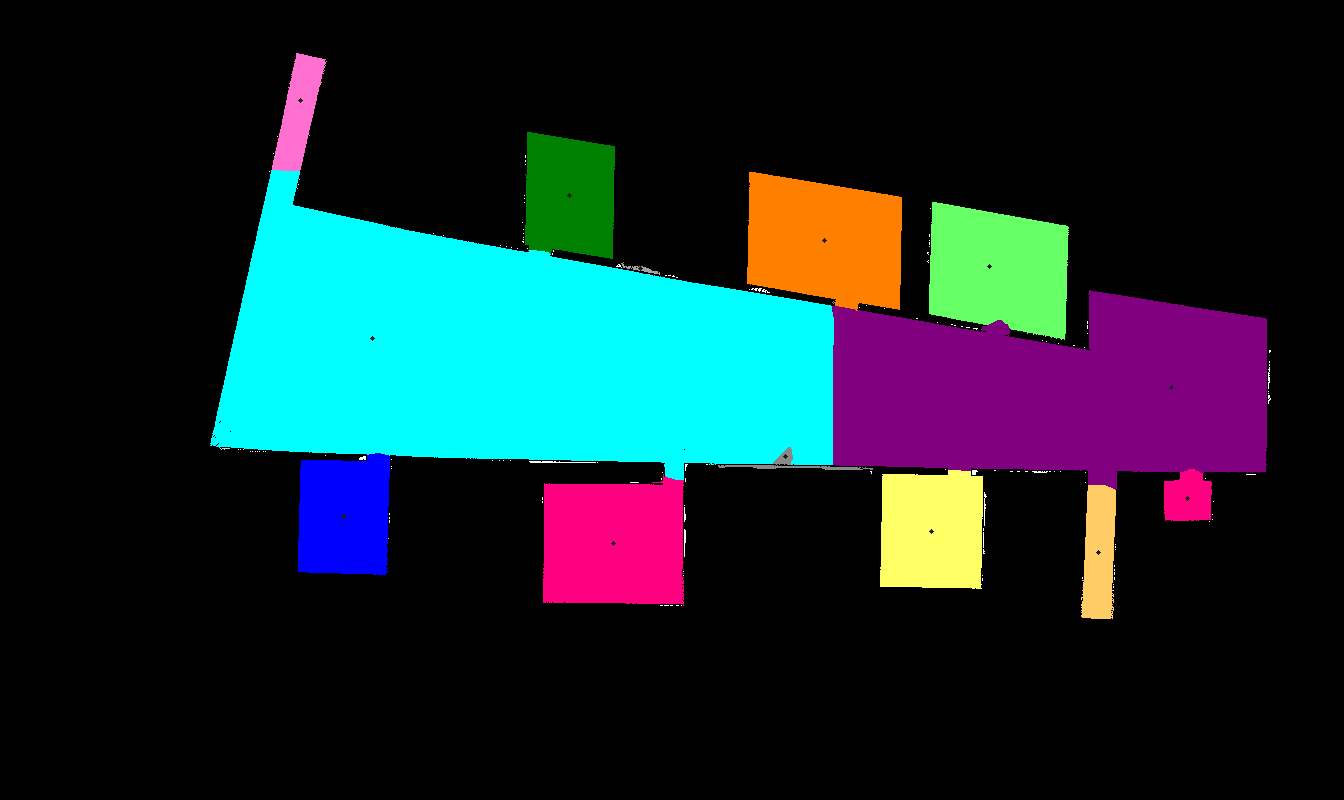} &
        \includegraphics[angle=0,width=0.35\columnwidth]{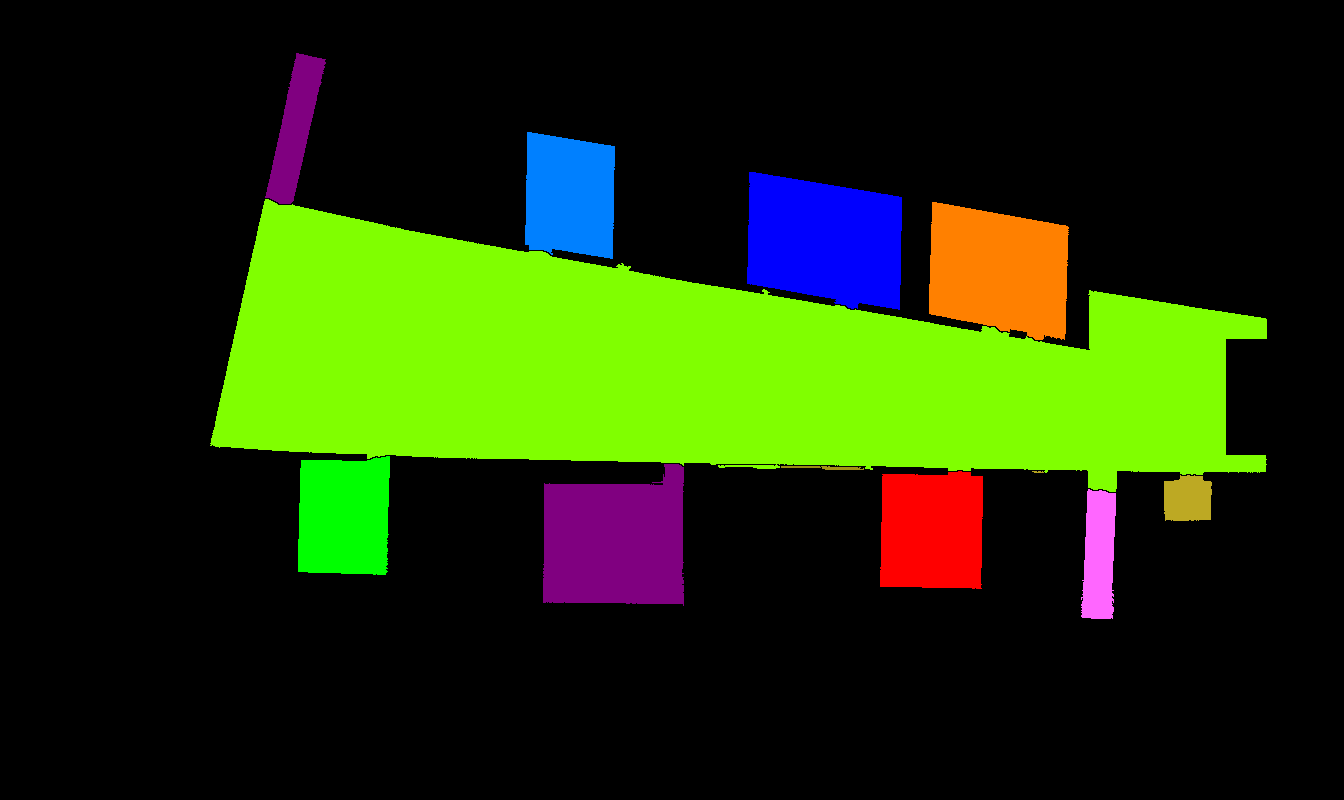} \\
        
        \includegraphics[angle=0,width=0.35\columnwidth]{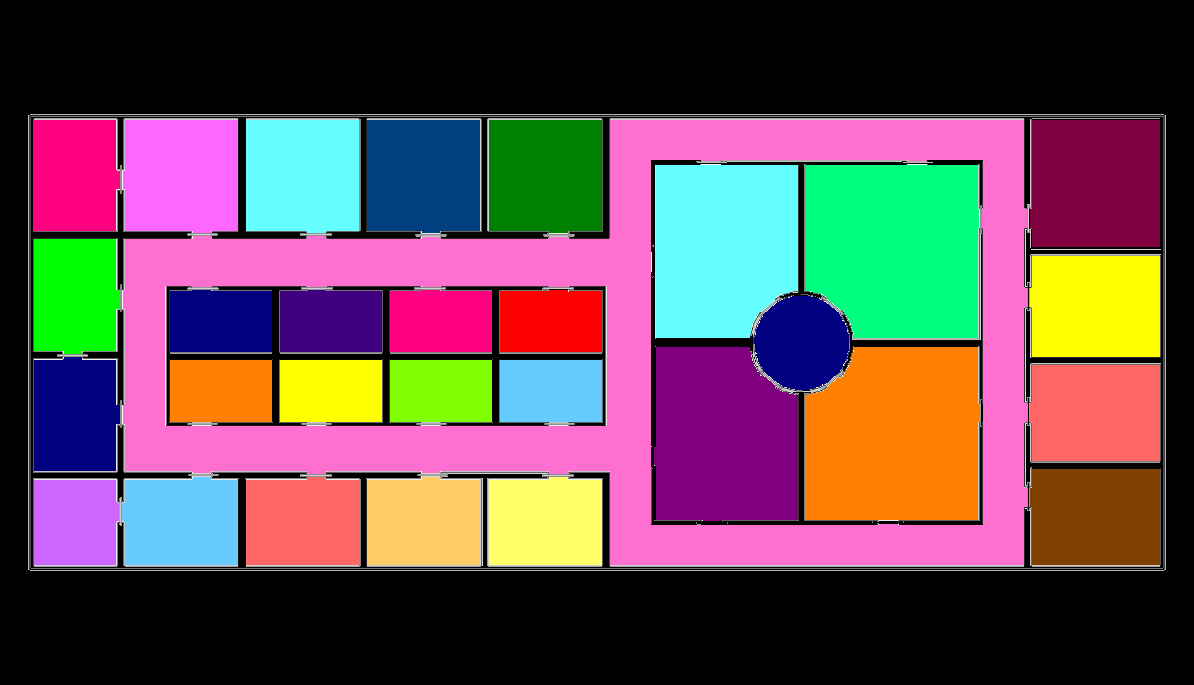} &
        \includegraphics[angle=0,width=0.35\columnwidth]{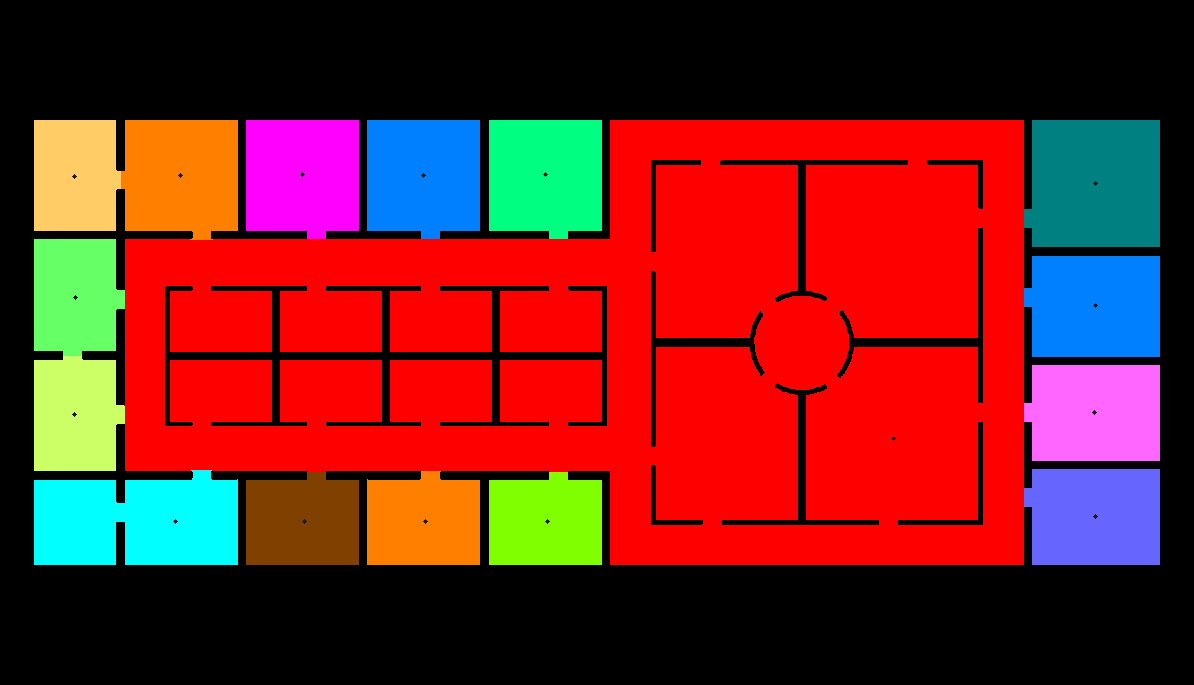} &
        \includegraphics[angle=0,width=0.35\columnwidth]{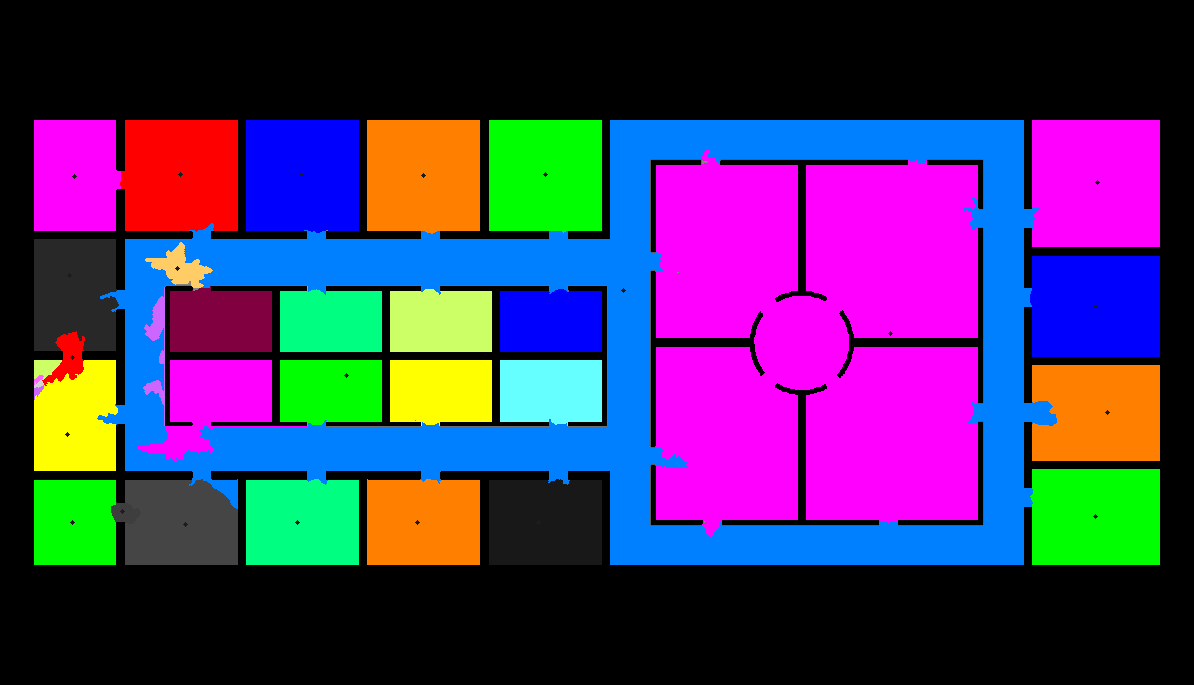} &
        \includegraphics[angle=0,width=0.35\columnwidth]{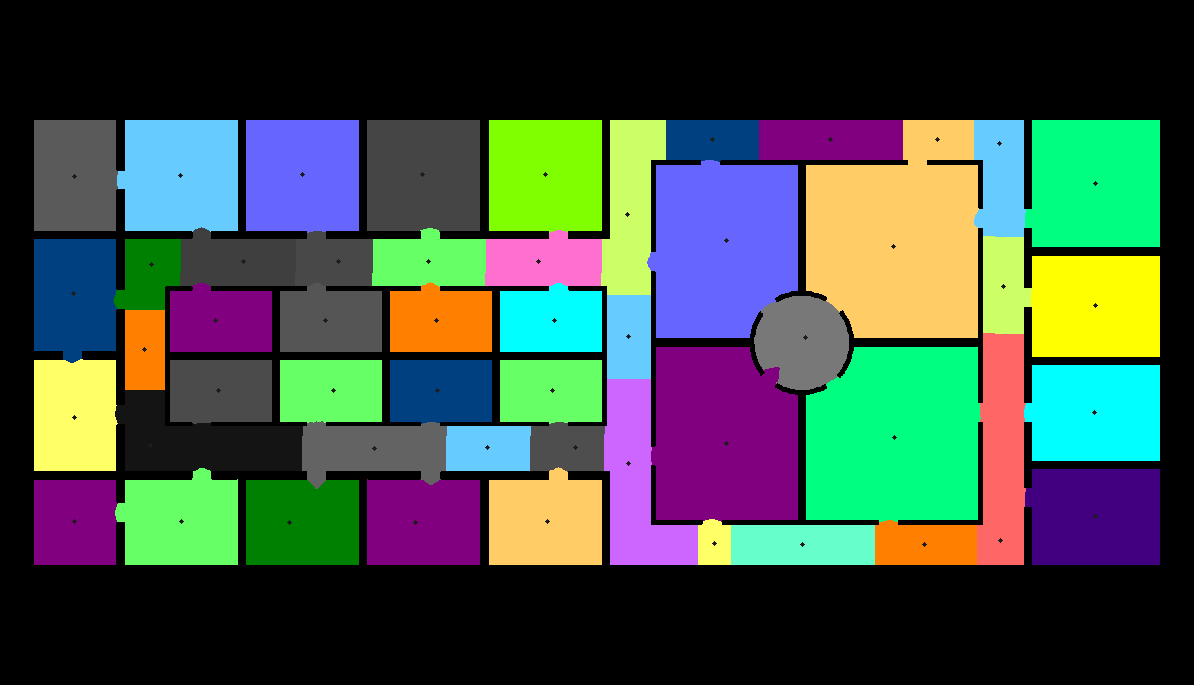} &
        \includegraphics[angle=0,width=0.35\columnwidth]{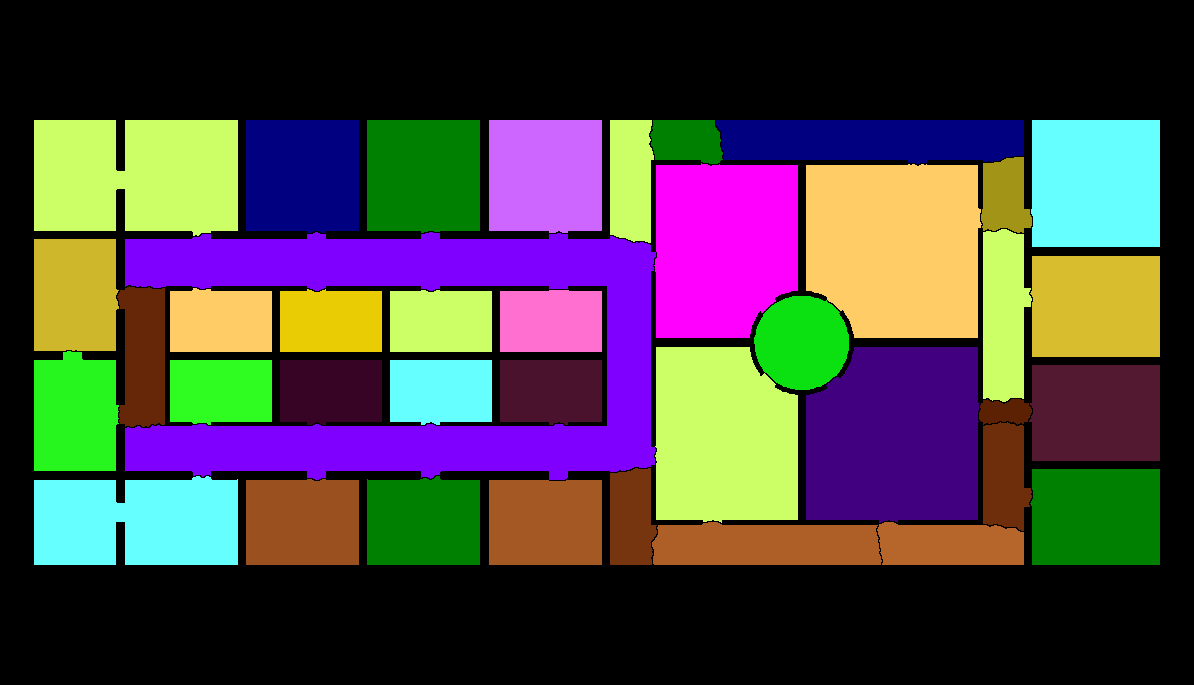} \\

        \includegraphics[angle=0,width=0.35\columnwidth]{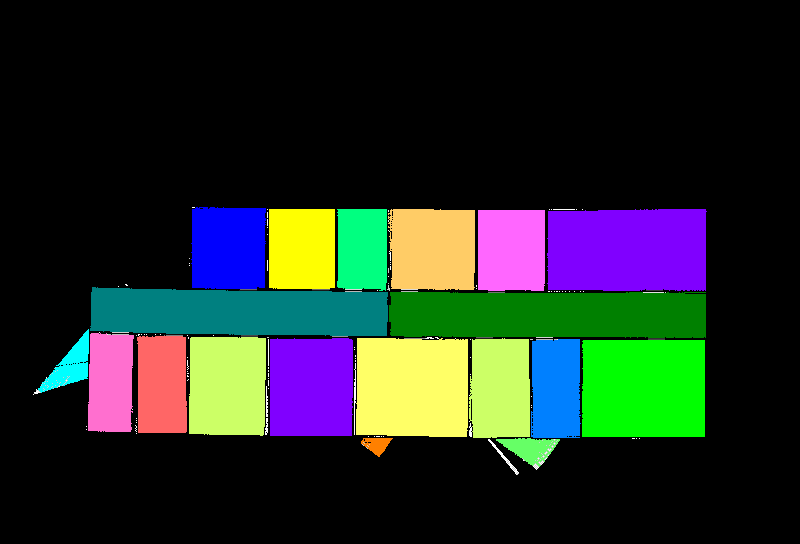} &
        \includegraphics[angle=0,width=0.35\columnwidth]{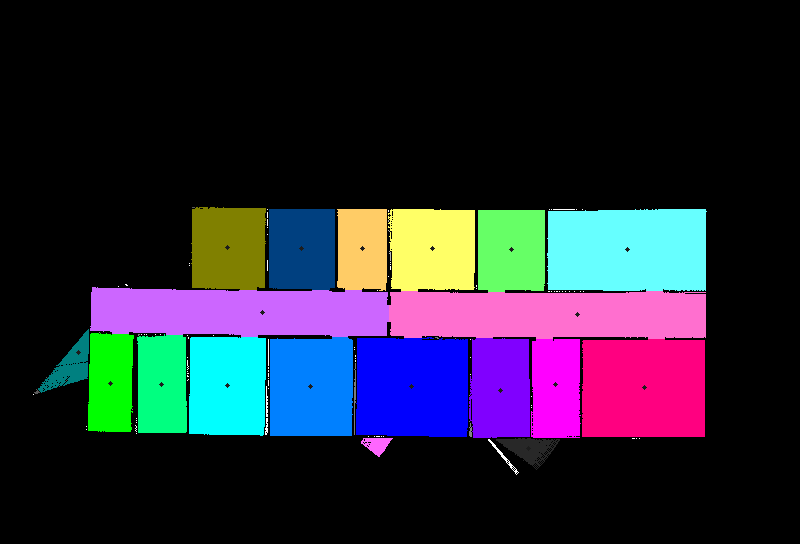} &
        \includegraphics[angle=0,width=0.35\columnwidth]{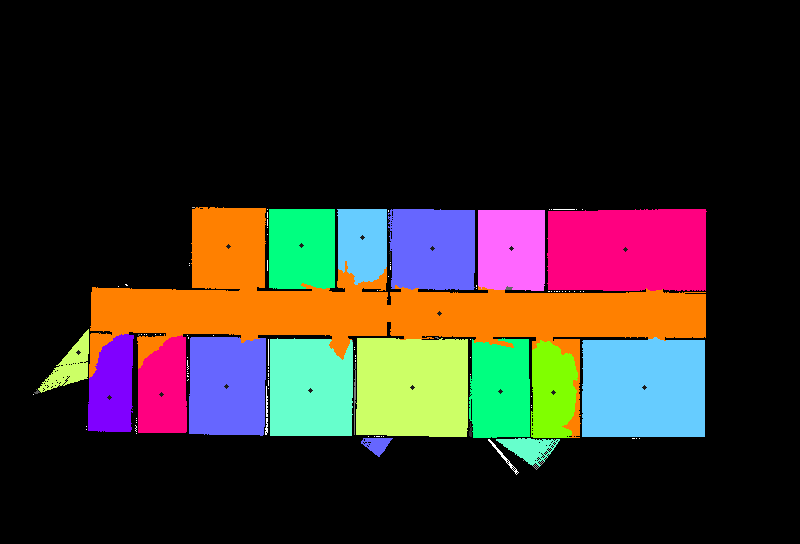} &
        \includegraphics[angle=0,width=0.35\columnwidth]{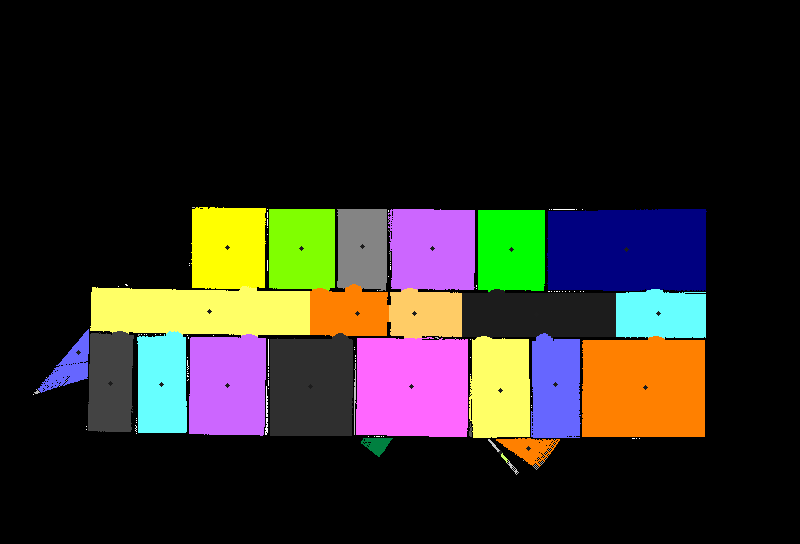} &
        \includegraphics[angle=0,width=0.35\columnwidth]{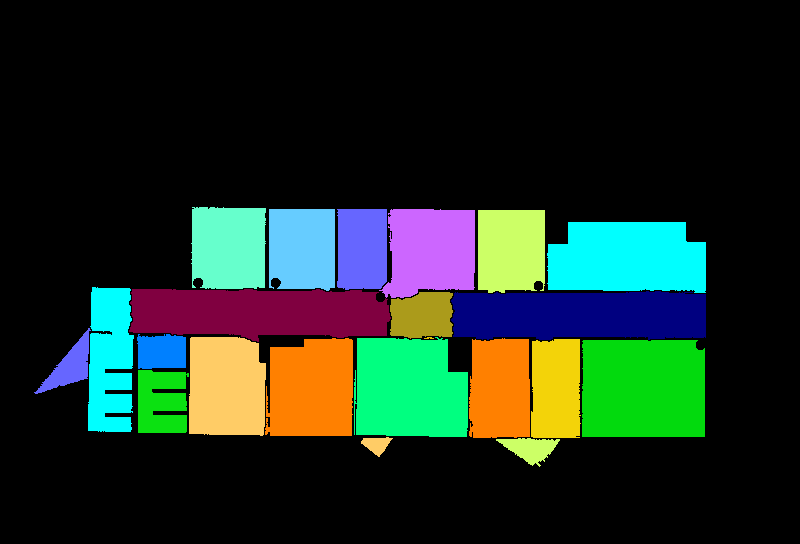} \\

        \includegraphics[angle=0,width=0.35\columnwidth]{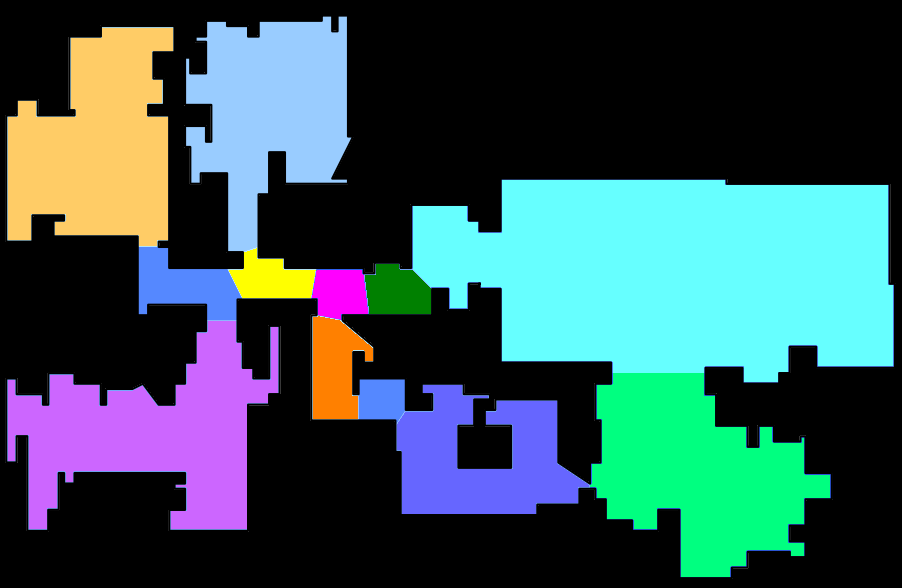} &
        \includegraphics[angle=0,width=0.35\columnwidth]{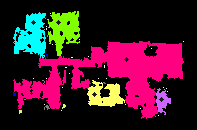} &
        \includegraphics[angle=0,width=0.35\columnwidth]{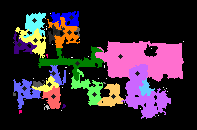} &
        \includegraphics[angle=0,width=0.35\columnwidth]{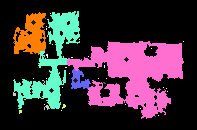} &
        \includegraphics[angle=0,width=0.35\columnwidth]{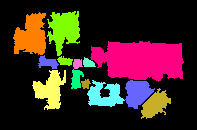} \\

        \includegraphics[angle=0,width=0.35\columnwidth]{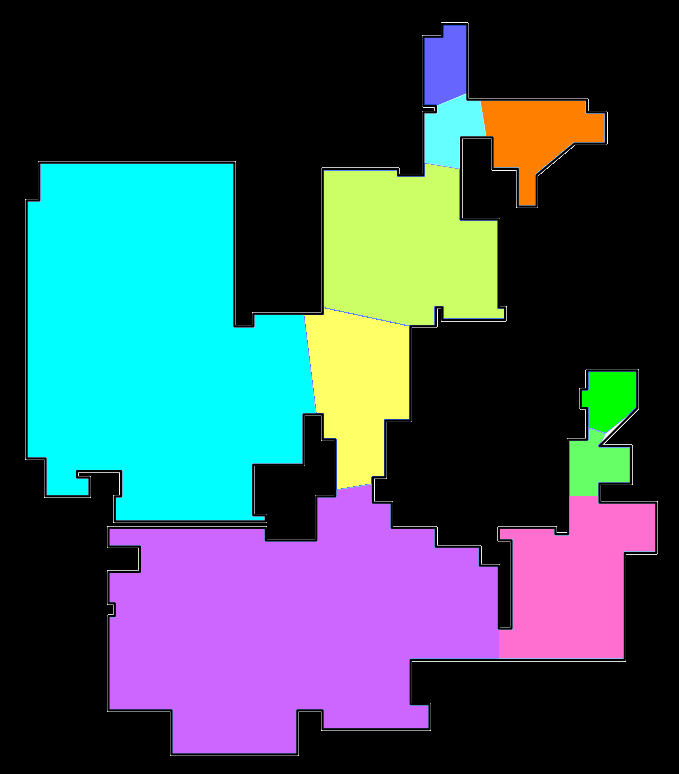} &
        \includegraphics[angle=0,width=0.35\columnwidth]{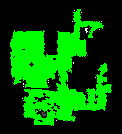} &
        \includegraphics[angle=0,width=0.35\columnwidth]{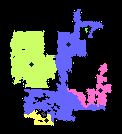} &
        \includegraphics[angle=0,width=0.35\columnwidth]{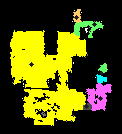} &
        \includegraphics[angle=0,width=0.35\columnwidth]{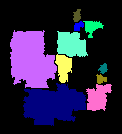} \\
    \end{tabular}
    \caption{Comparing \rseg{} against the best methods presented in~\cite{boreman_16} depicting ground truth from human labeling (first column),    
             morphological segmentation (second column), feature-based segmentation (third column), Voronoi graph-based segmentation (forth column),
             and \rseg{} (fifth column).The first three maps are taken from~\cite{boreman_16}, and the last two were generated on cleaning robots.}
\label{F:comp_maps}
\end{figure*}
Figure~\ref{F:comp_maps} visually depicts ground truth labels and segmentation results for some of the test cases used in our evaluation. 
Table~\ref{T:results} provides the averaged precision and recall for all methods applied on 20 maps generated by a laser-based mapping and 20 maps generated by bumper-based mapping. 
Precision and recall are computed accoding to the method presented in~\cite{boreman_16}. Ground truth data has been generated by human labeling.
It can clearly be seen that \rseg{} yields higher precision than all other methods on both data sets either with or without clutter.
Morphological segmentation yields better results in recall on heavily cluttered maps.
\begin{table*}[]
\centering
\caption{Averaged recall and precision over 20 laser-based maps with and without clutter (obtained from \cite{boreman_16}), and 20 maps from bumper based mapping.}
\label{T:results}
\begin{tabular}{|c|c|l|lllll|}
\hline
\multicolumn{1}{|l|}{}                        &                                                  &           & Morphological             & Distance        & Voronoi         & Feature-Based   & \multicolumn{1}{l|}{RoomSeg} \\ \hline
\multirow{4}{*}{Laser}~ \cite{boreman_16}       & \multirow{2}{*}{clutter}                         & precision & 84.9 $\pm$ 7.5            & 83.4 $\pm$ 6.5  & 88.3 $\pm$ 5.2  & 81.4 $\pm$ 12.9 & \textbf{93.4 $\pm$ 3.1}    \\
                                              &                                                  & recall    & 84.2 $\pm$ 6.4            & 76.4 $\pm$ 11.8 & 86.8 $\pm$ 4.5  & 81.9 $\pm$ 11.1 & \textbf{90.7 $\pm$ 3.1}    \\ \cline{2-8} 
                                              & \multicolumn{1}{l|}{\multirow{2}{*}{no clutter}} & precisoin & 81.6 $\pm$ 8.4            & 82.0 $\pm$ 9.0  & 88.6 $\pm$ 5.2  & 85.9 $\pm$ 5.7  & \textbf{92.7 $\pm$ 3.8}    \\
                                              & \multicolumn{1}{l|}{}                            & recall    & \textbf{98.0 $\pm$ 2.5} & 96.8 $\pm$ 2.8  & 94.8 $\pm$ 2.3  & 90.3 $\pm$ 7.0  & 95.8 $\pm$ 3.7               \\ \hline
\multicolumn{1}{|l|}{\multirow{2}{*}{Bumper}} & \multirow{2}{*}{clutter}                         & precision & 59.5 $\pm$ 21.8           & 73.3 $\pm$ 11.3 & 65.2 $\pm$ 22.9 & 81.6 $\pm$ 7.8  & \textbf{94.6 $\pm$ 2.9}    \\
\multicolumn{1}{|l|}{}                        &                                                  & recall    & \textbf{96.0 $\pm$ 5.0} & 84.4 $\pm$ 8.0  & 93.1 $\pm$ 6.6  & 77.0 $\pm$ 11.3 & 86.7 $\pm$ 8.7               \\ \hline
\end{tabular}
\end{table*}

\subsection{Room-by-Room Cleaning}
In this section we compare room-by-room cleaning based on \rseg{} with
conventional systematic cleaning~\cite{goel2013systematic} that does not take room structures into account.
This experiment was executed according to Figure~\ref{F:workflow}. 
During the first phase, the robot explores the house and generates a grid map.  
This grid map is used as input for the region segmentation, which returns a set
of cleaning regions represented as polygons and corresponding starting locations.
Then, the optimal execution sequence to visit each region is computed by a TSP solver that takes real world travel distances into account.
Note that all this computation takes place onboard the robot.
The cleaning schedule is then sequentially executed by (1) navigating to each waypoint and (2) executing systematic coverage~\cite{goel2013systematic}
within each region.
\begin{figure}
    \begin{tabular}{c}
        \includegraphics[angle=0,width=\columnwidth]{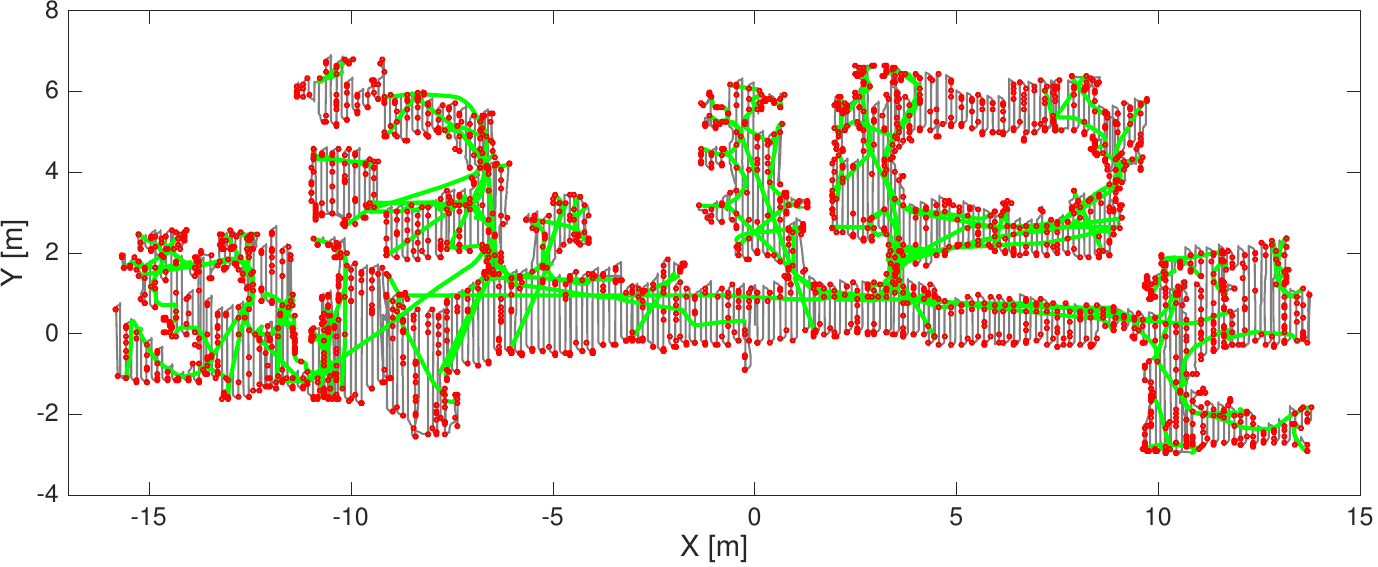} \\
		(a) \\
        \includegraphics[angle=0,width=\columnwidth]{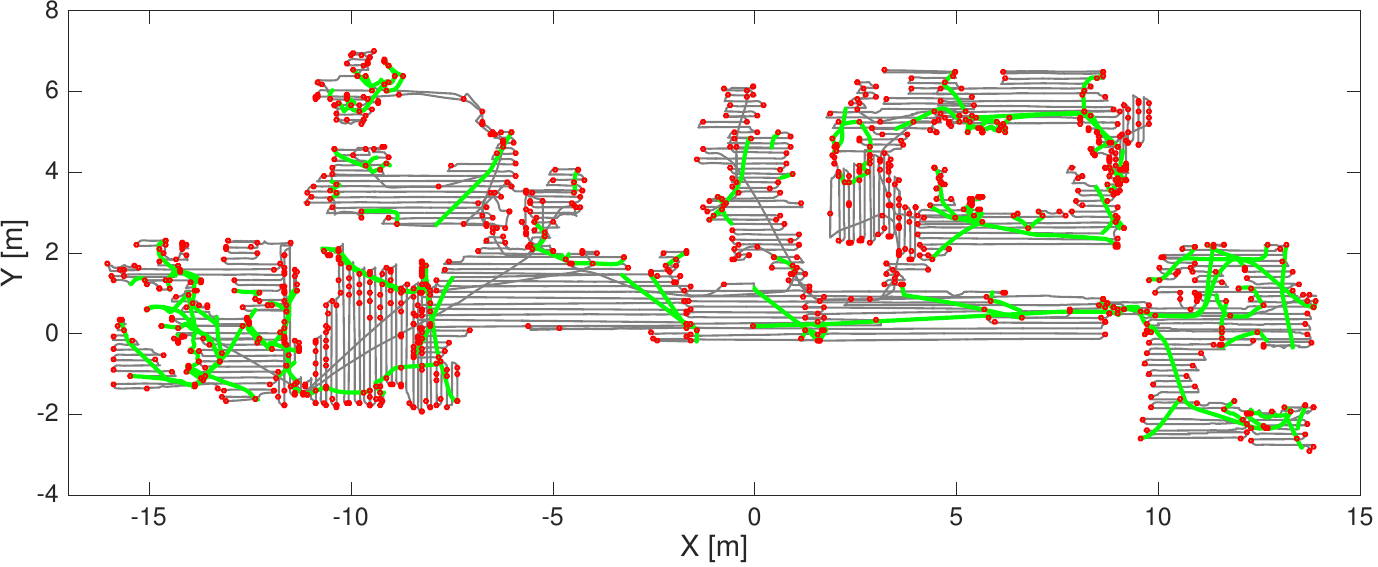} \\
		(b)
    \end{tabular}
 \caption{Comparing the execution behavior of (a) conventional 
systematic cleaning~\cite{goel2013systematic}
with (b) room-by-room cleaning based on \rseg{}. The gray lines indicate the robot trajectory, red dots sharp turns, and green lines extra navigation (non-cleaning) to travel towards open frontiers.}
\label{F:traj}
\end{figure}
As can be seen from Figure~\ref{F:traj} room-by-room cleaning executes longer ranks causing less turning actions on the robot. Also the undesired traveling between open frontiers has been reduced. While conventional 
systematic cleaning needed
in total 2.32 hours, of which 0.52 hours were for path following and 1.8 hours for cleaning,
room-by-room cleaning needed only 1.9 hours of which 0.3 hours were for path following and 1.6 hours for cleaning.
Overall, the total execution time decreased to $82 \%$, path following to $63 \%$, and turning down to $66 \%$.

\section{Conclusion and Outlook}
\label{sec:conclusion}
We introduced \rseg{}, a method that leads to room segmentation on grid maps that outperforms 
state of the art methods.
The method has been utilized for systematic room cleaning in a large test environment on the \roomba $980$.
Presented results clearly show improvements in cleaning performance and thus indicate
that the method is well suited for being deployed on domestic robots.
At the time of writing this paper, the method has been internally tested on 
several thousand individual grid maps.

In future work we will focus on the automated improvement of the segmentation process based
on user feedback. User data on modified region graphs will allow us to deploy Convolutional Neural Networks (CNNs)
for improving the discrimination between clutter and room structure, 
as well as, to learn more accurate heuristic rules for region merging.

\bibliographystyle{IEEEtran.bst}
\bibliography{biblio}

\end{document}